\RequirePackage{fix-cm}
\documentclass[12pt]{article}
\usepackage[utf8]{inputenc}
\usepackage{amsmath,amssymb}
\usepackage{graphicx}
\usepackage{booktabs}
\usepackage{caption}
\usepackage{array}
\usepackage[a4paper,margin=2.5cm]{geometry}
\usepackage{parskip}
\usepackage{authblk}
\usepackage{microtype}
\usepackage[table,dvipsnames]{xcolor}
\definecolor{CitationColor}{RGB}{0, 0, 150}
\definecolor{LinkColor}{RGB}{200, 0, 0}
\usepackage{hyperref}
\usepackage{placeins}
\usepackage{array,longtable,colortbl}
\usepackage{needspace}
\usepackage[american]{babel}
\usepackage[backend=biber,style=apa,natbib=true]{biblatex}
\usepackage{hyperref}
\usepackage{hyperref}
\hypersetup{
    colorlinks=true,
    citecolor=CitationColor,
    linkcolor=LinkColor,
    urlcolor=CitationColor,
    pdfpagemode=FullScreen,
    linktocpage=true,
    pdftitle={Engression: Modeling Principles, Recent Advances, and Applications to Time Series Forecasting},
    pdfauthor={Tanujit Chakraborty, Nilasha Majumdar, Muhsina VS, and Grace Younes}
}
\title{Engression: Modeling Principles, Recent Advances,\\ and Applications to Time Series Forecasting}
\author[1,2]{Tanujit Chakraborty}
\author[1]{Nilasha Majumdar}
\author[1]{Muhsina VS}
\author[1]{Grace Younes}
\affil[1]{SAFIR, Sorbonne University Abu Dhabi, United Arab Emirates}
\affil[2]{Sorbonne Center for Artificial Intelligence, Sorbonne Universit\'e, Paris, France}

\date{}

\begin{document}
\maketitle

\begin{abstract}
Engression is a distributional regression approach that represents a conditional distribution through a neural generator and estimates it using a strictly proper loss. A fitted model produces samples from which point predictions, quantiles, and prediction intervals can be obtained. This chapter provides a practical introduction to engression, with emphasis on model construction and applications to univariate, multivariate, and spatiotemporal time series. We explain the roles of latent noise, nonlinear transformations, and the energy loss; describe training and prediction workflows; and discuss how temporal and spatial architectures extend the original formulation. Two case studies, spanning epidemiology and air quality forecasting, illustrate these applications to time series forecasting. For weekly dengue and malaria incidence in Venezuela, engression variants achieved lower continuous ranked probability scores (CRPS) in 16 of 27 paired comparisons with models fitted using Gaussian likelihoods. For daily PM\textsubscript{10} concentrations at 17 monitoring stations in Mumbai, the graph convolutional and spatially weighted variants achieved lower CRPS than the multivariate recurrent engression baseline in the 90-day test window. 

\end{abstract}

\section{Introduction}
Many prediction problems require more than a single expected outcome. For instance, a public health analyst may need the probability that incidence exceeds a response threshold, a hydrologist may need
alternative runoff trajectories, and an environmental scientist may need uncertainty about conditions across several monitoring sites. A point forecast is useful in each setting, but it does not describe
the range of plausible outcomes or the dependence between them \parencite{besher2026, pathak2026}. These requirements motivate learning a conditional predictive distribution, which characterizes the distribution of the target (future) given covariates (history).

Distributional prediction can be approached in several ways, including parametric techniques, quantile regression, and modern generative learning. A parametric model specifies a distribution family and estimates its parameters, while quantile regression estimates selected conditional quantiles directly from observed data \parencite{koenker1978}. Conditional generative models instead learn a transformation that maps an observed input and a random latent variable to an output. Engression, introduced by \textcite{shen2025}, combines a neural conditional generator with an energy-based training criterion. Engression models the conditional distribution of a response by transforming a random input through a function of the predictors. The model is estimated by comparing generated responses with observed responses through an energy score. This formulation is particularly useful when the response is a vector, such as a forecast trajectory or a field observed at several locations, for which a joint density can be difficult to specify. The original work also investigates extrapolation under a structured pre-additive noise model. The taxonomy of \textcite{besher2026} places engression among methods that incorporate uncertainty in the forecasting model itself.

Recent studies extend this perspective to sequential data. \textcite{kraft2026} integrate engression with a long short-term memory network to model rainfall--runoff distributions and generate environmental time series. \textcite{pathak2026} develop multivariate and spatiotemporal architectures for probabilistic epidemic forecasting: Multivariate Engression Networks (MVEN), Spatiotemporal Engression Networks (STEN), and Graph Convolutional Engression Networks (GCEN). Attention-based engression generators for multivariate and spatiotemporal series have also been proposed \parencite{pathak2026transformer}.
These developments provide a useful progression from a general regression framework to models that exploit temporal histories and spatial relationships.

These applications shift the object of interest from a scalar response to a sequence of future observations, potentially at several locations. The training score and the dependence induced by the generator then have direct implications for the distribution of aggregates and extremes. The chapter sets out the statistical formulation of engression and its extension to time series. The empirical studies use dengue and malaria incidence in Venezuela to compare engression with Gaussian likelihoods and daily PM\textsubscript{10} in Mumbai to examine alternative temporal and spatial architectures. In both studies, point accuracy and the quality of the forecast distribution are evaluated on the same held-out observations.


\section{Engression}\label{sec:engression}
\label{sec:foundations}

\subsection{Conditional generators}

Let \(X\in\mathbb R^p\) be a predictor vector and \(Y\in\mathbb R^d\) a response. Engression approximates the law of \(Y\mid X=x\) by the law of
\begin{equation}
    Y_\theta=G_\theta(X,U),\qquad U\sim P_U,\qquad U\perp X,
    \label{eq:generator}
\end{equation}
where \(G_\theta\) is a parameterized function and \(P_U\) is a fixed noise distribution, commonly Gaussian or uniform. For a fitted model at \(x\), independent latent variables \(u^{(1)},\ldots,u^{(M)}\) give independent conditional draws \(\widehat y^{(m)}=G_{\widehat\theta}(x,u^{(m)})\). Dependence among the components of each \(\widehat y^{(m)}\) is determined by the generator and the way it uses the latent variables. This distinction permits a single draw to represent an entire forecast trajectory.

A strictly proper score identifies the conditional law at supported predictors in the population. The latent representation is generally nonunique. For instance, rotating a standard Gaussian latent vector leaves its distribution unchanged, so composing the generator with the rotation leaves the induced law and its expected score unchanged. The integration of conditional distribution estimation and extrapolation with engression requires two key components: formulating $G_{\theta}(X, U)$ as a pre-additive noise model and optimizing it using the energy score loss, which we describe below.

\subsection{Additive models}

The following scalar specifications differ in where the noise enters, rendering the noise model post-additive and pre-additive, respectively:
\begin{equation}
    Y=g(X)+\eta,\qquad
    Y=g(X+\eta),\qquad \eta\perp X.
    \label{eq:noise}
\end{equation}
Under the post-additive specification, the conditional distribution is a translation of the noise law. In contrast, under the pre-additive specification on the right, the nonlinearity of \(g\) can change conditional dispersion and asymmetry with \(X\). 
Post-additive location-scale models also allow the conditional spread to vary, for example through \(Y=\mu(X)+\sigma(X)\eta\).


The generator in Equation~\eqref{eq:generator} also accommodates noise concatenated with the predictors or added to a hidden representation, reducing different conditional distributions even with the same latent law. In the extrapolation analysis of \textcite{shen2025}, restrictions on the scalar response map and on the noise law permit identification on parts of the predictor space beyond the observed support. A forecast beyond the sample endpoint can still condition on a history within the training support. Conversely, a new regime can produce histories outside that support even at a short horizon. \textcite{sola2026} study a distinct extrapolation problem in which training observes individual active inputs and prediction requires their joint effects. 

\subsection{Estimation by the energy score}

For independent \(Z,Z'\sim Q\) and observation \(y\), the energy score in loss orientation is
\begin{equation}
    \mathrm{ES}_\beta(Q,y)=
    \mathbb E\lVert Z-y\rVert_2^\beta
      -\tfrac12\mathbb E\lVert Z-Z'\rVert_2^\beta,
      \qquad 0<\beta<2.
    \label{eq:energy}
\end{equation}
The first term penalizes the distance from a draw to the true observation, and the second accounts for dispersion among the draws. Under the corresponding moment condition, the score is strictly proper, so the true distribution uniquely minimizes the expected score \parencite{gneiting2007}. In the scalar case with \(\beta=1\), the energy score equals the continuous ranked probability score (CRPS),
\begin{equation}
    \operatorname{CRPS}(F,y)
      =\int_{-\infty}^{\infty}
          \{F(z)-\mathbf{1}(y\leq z)\}^2\,\mathrm dz ,
    \label{eq:crps}
\end{equation}
where \(F\) is the predictive cumulative distribution function. For a vector, averaging scalar CRPS values assesses the marginal distributions. Applying Equation~\eqref{eq:energy} to the full vector scores the joint distribution.

For a training pair \((x,y)\), an unbiased Monte Carlo estimator of Equation~\eqref{eq:energy} from \(M\geq 2\) independent draws is
\begin{equation}
  \widehat{\mathrm{ES}}_\beta
    =\frac1M\sum_{m=1}^M\lVert \widehat y^{(m)}-y\rVert_2^\beta
      -\frac{1}{2M(M-1)}
        \sum_{m\ne m'}\lVert\widehat y^{(m)}-\widehat y^{(m')}\rVert_2^\beta.
  \label{eq:empirical-energy}
\end{equation}
The estimator in Equation~\eqref{eq:empirical-energy} is unbiased for the energy score in Equation~\eqref{eq:energy}; its second term averages the \(M(M-1)\) ordered pairs of distinct draws.
\textcite{chen2026engression} analyze neural engression under independent sampling, separating approximation error, stochastic estimation error, and Monte Carlo error. Their rates rely on compositional smoothness of the target generator. \textcite{huang2026reverse} derive finite-sample energy-distance bounds and study how error propagates across learned reverse transitions. Extending such guarantees to overlapping forecast windows would require control of temporal dependence in the estimation error. A larger ensemble at prediction reduces simulation error for a fixed fit and leaves the training objective unchanged.

\subsection{Structured responses and predictors}

The response space determines which discrepancies are meaningful in the training score. For example, for a direction, ordinary differences on \([0,2\pi)\) give a large discrepancy to two angles that are close across the origin. \textcite{pathak2026angle} extend engression to circular outcomes through a generator on the unit circle and a generalized circular energy score. Their formulation considers distances that respect circular geometry, including chordal distance between unit-vector representations. Circular engression has been applied to a range of statistical problems involving circular responses, such as prediction of directions, sufficient dimension reduction, extrapolation, and conditional distribution equality testing.

In contrast, right censoring poses a different problem because some event times are known only to exceed a censoring time. \textcite{pathak2026ensurv} introduce EnSurv, which utilizes a preadditive generator and complete censored responses using a pooled Kaplan--Meier tail distribution in the energy-score objective. They distinguish the resulting completion target from the conditional survival distribution. Their application concerns predicting time to kidney graft failure with engression as the base methodology.

\textcite{shen2026generalized} develop generalized engression models for dependent responses with continuous, binary, and count components. Type-specific links enforce the support of each margin, and stochastic smoothing provides a differentiable training formulation for discrete components. This construction is relevant when a single forecasting system must represent event indicators, counts, and continuous measurements jointly. On the predictor side, \textcite{henzi2026} use a strictly proper score to learn a lower-dimensional representation \(r(X)\). Population sufficiency for distributional regression means \(\mathcal L(Y\mid X)=\mathcal L(Y\mid r(X))\) almost surely, so reducing the history to a latent state is justified only to the extent that it retains the information needed for the entire predictive law.

A separate extension concerns the generator, where \textcite{shen2025reverse} compose several learned reverse transitions to represent complex distributions and each transition is fitted by engression. The resulting sequence of generation steps is indexed by the corruption and recovery process. An autoregressive forecast advances the time index of the target observations.

Engression also appears in conditional simulation outside forecasting. Frengression uses a causal parameterization to generate observational and interventional data, including longitudinal settings \parencite{yang2025frengression}. The distributional instrumental-variable method uses a generative estimator for interventional distributions under nonlinear identification assumptions \parencite{holovchak2025}. Emputation uses a generative imputation model to estimate the conditional distribution of missing variables under stated identifying assumptions \parencite{yang2026emputation}. The identification conditions in these settings concern the intervention or missingness mechanism.

\section{Engression for time series}
\label{sec:eng-build}

\subsection{Forecast information and training windows}

Let \(\mathcal F_t\) denote the information available when a forecast is issued at time \(t\), and let \(Y_{t+1:t+H}\) be the target over the next \(H\) steps. The forecasting problem is to estimate the law of \(Y_{t+1:t+H}\) conditional on \(\mathcal F_t\). Historical observations, static features, and known future inputs such as calendar variables may enter this conditioning set. 

For one scalar series, a training set with lookback \(p\) and forecast horizon \(H\) consists of pairs
\[
\mathcal D=\{(y_{s-p+1:s},y_{s+1:s+H}):p\leq s\leq T-H\},
\]
where the input windows may overlap. Partition membership depends on the dates of the target block, while the input may include preceding observations from an earlier partition. A chronological validation design estimates transformations and model weights on the training period and selects a configuration on later data. After selection, the model may be refitted using both periods. Repeated latent draws in each minibatch furnish the ensemble for the energy loss, with gradients taken through the generator. Validation with a fixed set of latent draws or a sufficiently large ensemble reduces simulation variation in model selection.

The response scale determines which discrepancies enter the energy loss. A nonnegative quantity can be generated with a positive output transformation, such as softplus, or modeled on a transformed scale and mapped back. When preprocessing is nonlinear, original-scale ensemble means are computed after inverting each member, since the inverse of a mean generally differs from the mean of the inverses. Rounding and clipping are additional operations on the predictive distribution and affect its probabilities, particularly at the boundary. In a multivariate series, a joint loss in original units is dominated by coordinates with large deviations, and per-variable standardization gives each coordinate a scale based on its pre-test variability.

\subsection{Temporal forecast models}
\label{sec:eng-univariate}

For a scalar series and available covariates \(c_t\), a direct engression model generates
\[
\widehat{\boldsymbol y}^{(m)}_{t+1:t+H} =
    G_\theta(y_{t-p+1:t},c_t,u^{(m)})\in\mathbb R^H,
\qquad u^{(m)}\sim P_U .
\]
The forecast head performs multi-step-ahead forecasting, i.e., it generates all \(H\) steps in one pass. Across the ensemble, dependence between lead times is determined by how those steps use the same stochastic representation. An alternative strategy is a recursive model, which estimates a one-step transition and advances each member using its own simulated history and new innovations from the specified latent law. A direct model is fitted for a specified horizon, whereas in a recursive forecast transition errors can accumulate as the model conditions on its own simulated outputs.

\textcite{kraft2026} concatenate independently sampled noise at each time step to the dynamic predictors in a rainfall--runoff model. Separate encodings of temporal and static inputs feed an LSTM, and the output transformation constrains the simulated discharge to be positive. The study varies the number of consecutive responses entering each energy-loss term. This choice determines whether the loss uses univariate errors or distances between successive discharge values treated as a block. \textcite{pathak2026transformer} use additive perturbations before Transformer processing in Enformer and introduce a graph convolutional encoder upstream of the perturbation and attention stages in GEnformer. These architectures generate a forecast trajectory from each noisy historical representation. The epidemic study in this chapter evaluates the EnTransformer implementation distributed in \texttt{engressionts} \parencite{tomar2026engressionts}.

\subsection{Multivariate and spatial architectures}
\label{sec:eng-multivariate}

\begin{figure}[tbp]
\centering
\includegraphics[width=\linewidth]{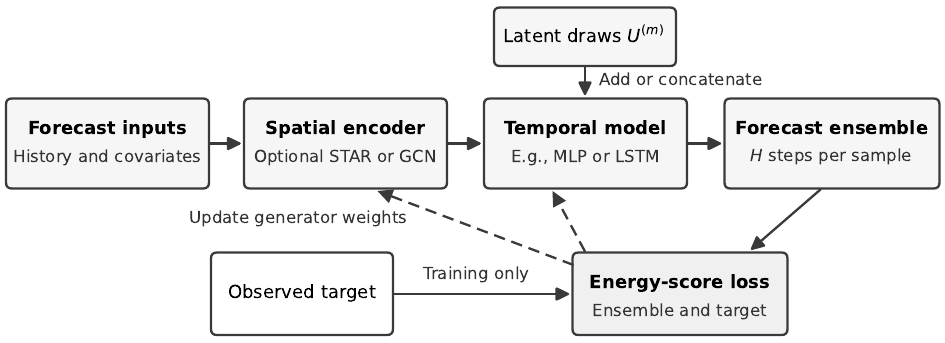}
\caption{Engression with temporal and optional spatial encoding. The optional spatial encoder is either a spatio-temporal autoregressive (STAR) spatial-lag embedding, as in STEN, or a graph convolutional network (GCN), as in GCEN. The training loss minimizes distances between generated forecasts and the observed target, and maximizes distances between members of the generated ensemble.
}
\label{fig:workflow}
\end{figure}

For \(N\) sites with \(D\) measurements per site and time, write \(Y_s\in\mathbb R^{N\times D}\). A forecast draw then has dimensions \(H\times N\times D\). The MVEN, STEN, and GCEN architectures of \textcite{pathak2026} share a recurrent forecast mechanism and differ in the features entering it. Let \(Z_s(i,:)\) be the features used at site \(i\) before noise injection, with \(s=t-p+1,\ldots,t\). In the additive form, the recurrent state and direct forecast can be expressed as
\begin{align}
(h_s^{i,m},c_s^{i,m})
    &=\operatorname{LSTM}_{\theta}\!\left(
         Z_s(i,:)+\eta_s^{i,m},\,
         h_{s-1}^{i,m},c_{s-1}^{i,m}\right),\\
\widehat Y^{(m)}_{t+1:t+H,i,:}
    &=\operatorname{reshape}_{H\times D}\!\left(Bh_t^{i,m}+b\right).
\label{eq:eng-node-readout}
\end{align}
Here \(h_s^{i,m}\) and \(c_s^{i,m}\) are the hidden and cell states for draw \(m\), and the output weights \(B,b\) are shared across sites. Concatenation is an alternative to adding \(\eta_s^{i,m}\). Figure~\ref{fig:workflow} locates these operations within the fitting procedure.

\paragraph{Multivariate engression network.}
MVEN takes \(Z_s=Y_s\) and applies the common temporal network separately to each site's perturbed history. Parameter sharing pools information for estimating \(\theta,B,b\), while each forecast is generated from the history at its corresponding site.

\paragraph{Spatiotemporal engression network.}
STEN derives features at several spatial lags using a weight matrix \(W\) and learned projections \(\Phi_\ell\). With \(W^0=I_N\), its spatial embedding is
\[
    Z_s=\operatorname{ReLU}\!\left(\sum_{\ell=0}^{L} W^\ell Y_s\Phi_\ell\right).
\]
The identity term preserves the local measurements and higher powers aggregate features along walks specified by \(W\). For example, row-normalized inverse-distance weights give more weight to nearby sites before the learned projection. When weights are estimated from observations, their estimation is part of the chronological fit.

\paragraph{Graph convolutional engression network.}
GCEN replaces the lag-weighted projection with graph convolutional networks (GCNs) that use neural message passing \parencite{kipf2017}. For mean aggregation and feature concatenation, the update of a node representation \(v_i^{(k)}\) at a fixed time takes the form
\[
\begin{aligned}
a_i^{(k)}&=\frac{1}{|\mathcal N(i)|}
               \sum_{j\in\mathcal N(i)}v_j^{(k)},\\
v_i^{(k+1)}&=\rho_k\!\left(
      \left[v_i^{(k)}\Theta_k\ \Vert\ a_i^{(k)}\Theta_k\right]\right),
      \qquad v_i^{(0)}=Y_s(i,:).
\end{aligned}
\]
The neighborhood \(\mathcal N(i)\) is determined by the graph, \(\Theta_k\) is a feature projection, \(\rho_k\) denotes the chosen activation, and \(\Vert\) denotes concatenation. The resulting embedding supplies the spatiotemporal embedding \(Z_s\) to the temporal module. For a complete binary graph with self-loops, the mean aggregate is the same at every site, and the local term retains site-specific information.

\paragraph{Spatial conditioning and forecast dependence.}
Let \(\mathbf Y_i=Y_{t+1:t+H,i,:}\) be the entire forecast at site \(i\), and let \(x_t\) contain the inputs available at the forecast origin. In the nodewise decoding in Equation~\eqref{eq:eng-node-readout}, write \(\mathbf Y_i=g_i(x_t,U_i)\), where \(U_i\) collects the latent perturbations used at site \(i\). If the encoder and fitted weights are fixed and \(U_1,\ldots,U_N\) are independent, the model implies
\[
 P_{\hat\theta}\!\left(\mathbf Y_i\in A_i\ \text{for all }i\mid x_t\right)
   =\prod_{i=1}^{N}P_{\hat\theta}(\mathbf Y_i\in A_i\mid x_t).
\]
This factorization applies to the nodewise additive construction of MVEN, STEN, and GCEN with independent perturbations \parencite{pathak2026}. STEN and GCEN allow spatial histories to affect each factor. A site trajectory can still exhibit dependence across forecast leads because all its leads use the same forecast state. Across forecast origins, the conditional means at two sites can move together even when their conditional covariance at any fixed origin is zero. The distinction is familiar from a vector autoregression, where cross-series lag coefficients determine how histories affect conditional means and the innovation covariance describes contemporaneous residual dependence.


\subsection{Downscaling and field reconstruction}

EnScale applies the same conditional distribution framework of engression to climate downscaling. \textcite{schillinger2026} estimates a two-stage map from global model output to regional fields, with an energy score at both the bias-adjustment and super-resolution stages. The temporally conditioned version uses the previous day to preserve persistence. The outputs contain multiple physical variables on a common spatial grid. UQ-SHRED uses an energy-trained recurrent decoder to recover a conditional distribution for a spatial field from a small set of sensor histories \parencite{gao2026uqshred}. Its primary target is field reconstruction from partial observations. This study illustrates why a multivariate output should be evaluated for spatial structure and cross-variable dependence as well as marginal accuracy.

\subsection{Software implementations}

The \texttt{engressionts} interface uses Darts \texttt{TimeSeries} objects for fitting and prediction \parencite{tomar2026engressionts}.
Its constructor's \texttt{num\_samples\_train} sets the number of draws used during training, while the same argument to \texttt{predict} sets the forecast ensemble size.
The forecast stores axes in time, response, and member order. After inversion of the fitted transformation, reordering these axes gives an array of shape \((S,H,d)\) for \(S\) members and \(d\) response coordinates.

The PyTorch interface of \texttt{stengression} uses sliding-window inputs of shape \((n_b,p,N,D)\) for batch size \(n_b\). A single forecast origin can be processed as a batch of \(S\) identical histories, producing an array of shape \((S,H,N,D)\) through independent perturbations. The GCEN constructor takes the graph, and STEN receives the spatial weight powers during fitting and prediction. The training losses used in the two applications are described in Section~\ref{sec:foundations}. 

\section{Forecast evaluation}\label{sec:eng-evaluation}

Existing studies utilize a range of metrics to evaluate forecast quality, ranging from point to probabilistic evaluation. Absolute error is minimized in expectation by the predictive median, and squared error by the predictive mean. In our empirical studies, we use the ensemble median for MAE and RMSE. The symmetric mean absolute percentage error (sMAPE) expresses the absolute error relative to the average of the forecast and observation magnitudes. MASE scales MAE by the mean absolute lag-one difference in the pre-test fitting data \parencite{hyndman2006}. RMSSE scales RMSE by the root mean squared lag-one difference.

CRPS evaluates a scalar predictive distribution. In a multi-step or multisite comparison, the arithmetic mean of marginal CRPS values summarizes the forecasts across leads or sites. For the forecast quantile \(q_\tau\), pinball loss is \(\max\{\tau(y-q_\tau),(\tau-1)(y-q_\tau)\}\). 

For a central \((1-\alpha)\) prediction interval \([l,u]\), empirical coverage records the fraction of observations in the interval. The interval score combines its width with a penalty when the observation is outside it \parencite{gneiting2007}.
\[
\mathrm{IS}_{\alpha}(l,u;y)
  = (u-l) + \frac{2}{\alpha}(l-y)_+
           + \frac{2}{\alpha}(y-u)_+ ,
\qquad a_+=\max(a,0).
\]

\section*{Forecast evaluation}\label{sec:eng-evaluation}

We evaluate both point forecasts and predictive distributions. Absolute error is minimized in expectation by the predictive median, and squared error by the predictive mean. In our empirical studies, we use the ensemble median as a single point forecast for all point metrics, including RMSE, so that every point measure refers to the same forecast. The symmetric mean absolute percentage error (sMAPE) expresses the absolute error relative to the average of the forecast and observation magnitudes. MASE scales MAE by the mean absolute lag-one difference in the pre-test fitting data \parencite{hyndman2006}. RMSSE scales RMSE by the root mean squared lag-one difference.

CRPS evaluates a scalar predictive distribution. For an ensemble \(x_1,\ldots,x_S\) it is computed as \(S^{-1}\sum_{s}|x_s-y|-(2S^2)^{-1}\sum_{s,s'}|x_s-x_{s'}|\). In a multi-step or multisite comparison, the arithmetic mean of marginal CRPS values summarizes the forecasts across leads or sites. For the forecast quantile \(q_\tau\), the pinball loss is \(\ell_\tau(y,q_\tau)=\max\{\tau(y-q_\tau),(\tau-1)(y-q_\tau)\}\). The \(\rho_\tau\) risk scales the total pinball loss by the total observed level, \(\rho_\tau=2\sum\ell_\tau(y,q_\tau)/\sum|y|\), with sums over all forecast leads and sites.

For a central \((1-\alpha)\) prediction interval \([l,u]\), empirical coverage records the fraction of observations in the interval. The interval score combines its width with a penalty when the observation is outside it \parencite{gneiting2007}:
\[
\mathrm{IS}_{\alpha}(l,u;y)
  = (u-l) + \frac{2}{\alpha}(l-y)_+
           + \frac{2}{\alpha}(y-u)_+ ,
\qquad a_+=\max(a,0).
\]
The tables report its mean as the Winkler score. Marginal quantiles define an interval at each coordinate; their nominal level does not in general give the probability of simultaneous coverage over a trajectory.

\section{Empirical evaluation}\label{sec:eng-empirical}

This section presents an empirical evaluation of engression-based temporal and spatiotemporal forecasting models, followed by a comparative analysis of their predictive performance and a discussion of the limitations of the study. The experimental framework considers two univariate datasets and one spatiotemporal dataset across two distinct forecasting horizons to assess the effectiveness of engression-based architectures in different forecasting settings. The empirical investigations are designed to assess the predictive performance and uncertainty quantification capabilities of the considered models through a comprehensive set of point and probabilistic evaluation metrics. The implementation code and detailed experimental results are made available in the accompanying GitHub repository (\url{https://github.com/NilashaMajumdar/engression-experiments}).

\subsection{Application to Univariate forecasting}\label{sec:eng-epidemic}

\subsubsection{Data: Dengue and malaria incidence in Venezuela}
For the empirical evaluation, we consider two weekly epidemic time series representing dengue and malaria incidence in Venezuela. Both datasets are obtained from the publicly available Epicasting repository\footnote{\url{https://github.com/mad-stat/Epicasting}}. The datasets comprise weekly reported case counts indexed by epidemiological year and week. Neither series contains missing observations, duplicate records, or negative case counts.

The dengue dataset comprises 660 weekly observations, spanning from the first epidemiological week of 2002 to the 36th week of 2014. Weekly case counts range from 165 to 3,606, with a mean of 1,038 and a median of 812. The temporal dynamics are characterized by recurrent epidemic waves of varying magnitudes, resulting in a strongly right-skewed distribution (skewness = 1.57) and substantial relative variability (coefficient of variation = 0.67).

The malaria dataset consists of 669 weekly observations, extending from the first epidemiological week of 2002 to the 45th week of 2014. Weekly case counts range from 189 to 2,295, with a mean of 854 and a median of 771. Unlike the dengue series, the malaria series exhibits more frequent short-term fluctuations without pronounced epidemic waves. Its distribution is moderately right-skewed (skewness = 1.04) and exhibits lower relative variability (coefficient of variation = 0.42). These contrasting temporal and distributional characteristics provide a suitable empirical setting for evaluating the predictive performance and uncertainty quantification capabilities of the engression-based forecasting models under different epidemic dynamics.

\subsubsection{Experimental Setup}\label{uni_exp_Setup}
We consider two forecasting horizons: 4 weeks for short-term forecasting and 13 weeks for long-term forecasting. For each horizon, the time series is partitioned chronologically into training, validation, and test sets. The final \textit{H} weeks are reserved for testing, while the \textit{V} weeks immediately preceding the test period are allocated for validation, where \textit{V}=9 for the 4-week horizon and \textit{V}=26 for the 13-week horizon. All preceding observations are used for model training. Whether to apply log(1 + y) before standardization is tuned per model, dataset and horizon (selected in 14 of 28 settings). The transformation is fitted on the training data during tuning and on training + validation for the final models.

The training configuration follows from \textcite{pathak2026}. Models are trained by minimizing the energy score with $\beta$ = 1, using M=2 noisy samples per training window \parencite{kraft2026, shen2025}. The Adam optimizer is employed for 100 training epochs, with a batch size of 32. Each model uses a 52-week input window, representing one year of historical observations, and generates forecasts for the entire horizon \textit{H}. Within each trial, the model is trained on the training set and evaluated on the validation set using the Continuous Ranked Probability Score (CRPS). The validation periods of 9 and 26 weeks are consistent with those adopted for weekly data in the referenced study. Hyperparameters were tuned using Optuna with a multivariate Tree-structured Parzen Estimator (TPE) sampler, with 100 trials per study and validation CRPS as the optimization objective. The common hyperparameters across all models included the learning rate in [10\textsuperscript{\textminus}\textsuperscript{5}, 10\textsuperscript{\textminus}\textsuperscript{1}] (log scale), dropout rate in [0, 0.5], noise distribution (Gaussian or uniform), noise scale in [0.1, 2.0] (log scale), and the optional application of the log(1 + y) transformation. Architecture-specific hyperparameters, such as the number of layers and hidden dimensions, were additionally tuned within predefined ranges. During tuning, the validation CRPS of each trial was averaged over three seeds and unpromising trials were stopped early by median pruning. The malaria EnBEATS studies used a slightly different architecture search space, and the four-week study completed 96 of the 100 trials. Forecast draws are transformed back to the case scale, and negative draws are set to zero.

For benchmarking, each engression model, implemented using the engressionts package\footnote{\url{https://pypi.org/project/engressionts}}, is paired with its corresponding conventional neural forecasting architecture implemented in Darts \citep{herzen2022}. The benchmark models comprise BlockRNN, TCN, Transformer, TSMixer, N-BEATS, N-HiTS, and TiDE. Each benchmark reuses the architecture, learning rate and transformation tuned for its engression counterpart; the two differ only in the training objective (energy score vs. Gaussian negative log-likelihood) and in how samples are generated. The comparison therefore isolates the effect of engression from that of the architecture. To account for stochastic variability, model training is repeated using five fixed random seeds (0--4). For each trained model, 50 independent forecast ensembles are generated, with each ensemble comprising 100 sample trajectories. The median of the sample trajectories is used as the point forecast, while the 2.5th and 97.5th percentiles define the corresponding 95\% prediction interval.

Forecast performance is assessed using both point-based and probabilistic evaluation metrics. Point forecast accuracy is measured using the Mean Absolute Error (MAE) and Root Mean Squared Error (RMSE). Probabilistic performance is evaluated using the CRPS, empirical coverage and mean width of the 95\% prediction interval, and the Winkler score for the 95\% interval. We additionally report the Mean Absolute Scaled Error (MASE) and pinball losses at the 0.80 and 0.95 quantiles. Each metric is first averaged across the 50 forecast ensembles for each random seed and subsequently averaged across the five seeds. All experiments are conducted using Python 3.13, PyTorch 2.11, and Optuna 5.1.0, on a single NVIDIA Tesla T4 GPU.

\subsubsection{Analysis of Results}
\begin{figure}[tbp]
\centering
\includegraphics[width=\linewidth,keepaspectratio]{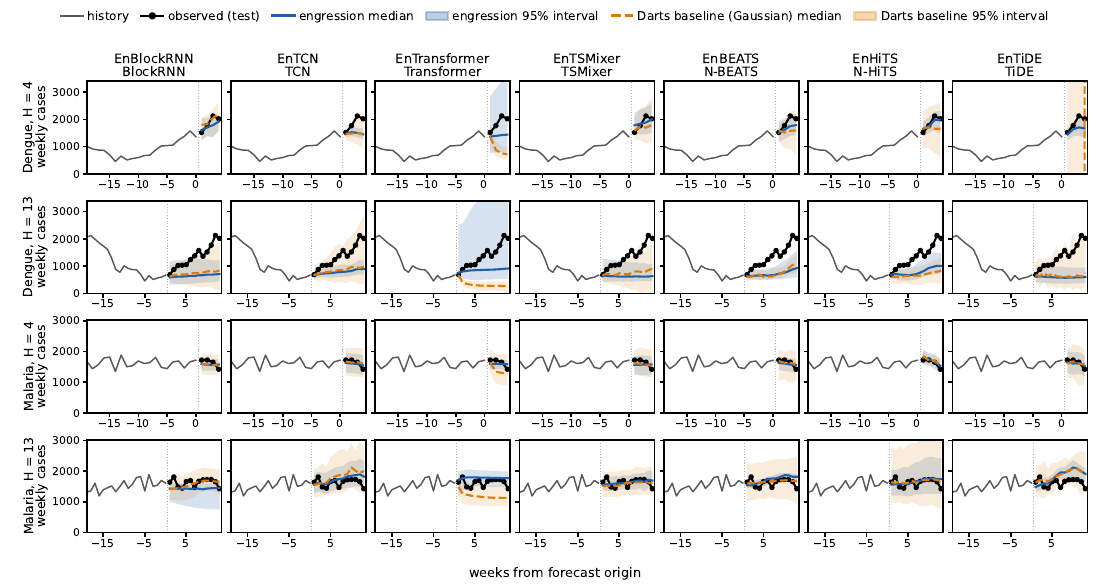}
\caption{Out-of-sample forecasts for each architecture (columns) and each dataset and horizon (rows). Each panel shows the last 20 weeks of history (grey), the observed test weeks (black), the engression median and 95\% interval (blue), and the Gaussian Darts median and 95\% interval (orange, dashed). Intervals pool all 5 seeds \texttimes{} 50 ensembles. Each row's y-axis is capped at 1.6 times the largest observed value, so very wide intervals are cut at the top edge. The Gaussian TiDE output in the four-week dengue panel comes from a diverged run (Table~\ref{tab:eng-epidemic}) and is shown for completeness only.}
\label{fig:eng-epidemic}
\end{figure}

Table \ref{tab:eng-epidemic} summarizes the predictive performance of the engression-based models and their corresponding Gaussian benchmarks on the Venezuela dengue and malaria datasets across the two forecasting horizons. Figure \ref{fig:eng-epidemic} illustrates the out-of-sample point forecasts and their corresponding 95\% prediction intervals. The results reveal that the relative performance of engression-based models varies across forecasting horizons, underlying architectures, and the temporal characteristics of the epidemic series.

For the short-term forecasting horizon (H = 4), engression-based architectures demonstrate favorable predictive performance across both datasets. In particular, EnHiTS achieves the lowest MAE, RMSE, MASE and CRPS on both datasets. Compared with its Gaussian counterpart, N-HiTS, EnHiTS reduces the CRPS by approximately 52.3\% and 31.3\% for dengue and malaria, respectively. Furthermore, engression-based models outperform their corresponding Gaussian benchmarks in terms of CRPS in four of the six architectural comparisons for dengue and five of the seven comparisons for malaria. These findings highlight the potential benefits of incorporating engression-based uncertainty quantification into conventional neural forecasting architectures for short-term epidemic forecasting.

\begin{table}[p]
\centering
\caption{Test performance for weekly epidemic forecasts in Venezuela. Dengue results. Each Darts benchmark follows its engression counterpart.}
\label{tab:eng-epidemic}
{\fontsize{9}{10.7}\selectfont
\setlength{\tabcolsep}{3.4pt}
\begin{tabular*}{\linewidth}{@{\extracolsep{\fill}}l*{9}{r}@{}}
\toprule
Model & MAE & RMSE & CRPS & Cov. & Width & MASE & Winkler & Pinball$_{0.80}$ & Pinball$_{0.95}$\\
\midrule
\multicolumn{10}{@{}l}{\textbf{Dengue, 4 weeks}}\\
EnBlockRNN & 201 & 249 & 165 & 0.54 & 392 & 1.96 & 3,643 & 98.8 & 79.1\\
\textit{BlockRNN} & 204 & 246 & 164 & 0.54 & 459 & 1.98 & 3,056 & 60.8 & 21.1\\
EnTCN & 371 & 438 & 329 & 0.25 & 275 & 3.61 & 10,035 & 243.3 & 244.8\\
\textit{TCN} & 381 & 445 & 263 & 0.80 & 873 & 3.71 & 1,694 & 156.9 & 45.4\\
EnTransformer & 442 & 490 & 301 & 1.00 & 2,254 & 4.31 & 2,254 & 137.2 & 53.2\\
\textit{Transformer} & 931 & 1,050 & 858 & 0.25 & 531 & 9.06 & 28,392 & 654.1 & 696.6\\
EnTSMixer & 176 & 208 & 126 & 0.88 & 812 & 1.71 & 1,123 & 62.9 & 25.8\\
\textit{TSMixer} & 207 & 265 & 145 & 0.99 & 1,124 & 2.01 & 1,159 & 67.1 & 22.8\\
EnBEATS & 205 & 242 & 145 & 0.77 & 640 & 2.00 & 1,459 & 78.2 & 38.0\\
\textit{N-BEATS} & 342 & 403 & 244 & 0.71 & 934 & 3.33 & 2,569 & 133.1 & 60.1\\
EnHiTS & 137 & 164 & 100 & 0.80 & 437 & 1.34 & 1,368 & 52.7 & 30.1\\
\textit{N-HiTS} & 308 & 361 & 209 & 0.93 & 1,382 & 3.00 & 1,830 & 86.0 & 36.2\\
EnTiDE & 252 & 295 & 216 & 0.36 & 328 & 2.46 & 5,397 & 156.3 & 137.8\\
\textit{TiDE} & div.* & div.* & div.* & 1.00 & div.* & div.* & div.* & div.* & div.*\\
\midrule
\multicolumn{10}{@{}l}{\textbf{Dengue, 13 weeks}}\\
EnBlockRNN & 709 & 806 & 575 & 0.40 & 805 & 6.92 & 11,284 & 421.2 & 315.7\\
\textit{BlockRNN} & 595 & 692 & 471 & 0.43 & 921 & 5.81 & 9,271 & 315.7 & 238.3\\
EnTCN & 572 & 670 & 515 & 0.11 & 355 & 5.58 & 15,600 & 393.5 & 392.0\\
\textit{TCN} & 516 & 617 & 333 & 0.96 & 1,275 & 5.03 & 1,448 & 175.6 & 28.5\\
EnTransformer & 511 & 626 & 376 & 0.96 & 2,363 & 4.99 & 2,773 & 251.3 & 104.3\\
\textit{Transformer} & 1,032 & 1,145 & 1,011 & 0.08 & 167 & 10.08 & 38,534 & 799.8 & 921.7\\
EnTSMixer & 736 & 849 & 618 & 0.38 & 687 & 7.19 & 13,721 & 471.3 & 383.7\\
\textit{TSMixer} & 608 & 709 & 457 & 0.43 & 1,067 & 5.93 & 6,295 & 296.8 & 176.4\\
EnBEATS & 630 & 713 & 563 & 0.08 & 385 & 6.16 & 16,290 & 434.8 & 419.4\\
\textit{N-BEATS} & 609 & 678 & 574 & 0.06 & 217 & 5.95 & 19,913 & 446.8 & 485.1\\
EnHiTS & 551 & 625 & 496 & 0.12 & 352 & 5.38 & 15,284 & 376.3 & 379.8\\
\textit{N-HiTS} & 676 & 763 & 589 & 0.10 & 585 & 6.60 & 16,199 & 437.0 & 410.3\\
EnTiDE & 766 & 876 & 669 & 0.19 & 574 & 7.48 & 18,073 & 508.7 & 469.9\\
\textit{TiDE} & 723 & 842 & 518 & 0.68 & 1,258 & 7.05 & 4,202 & 351.5 & 137.9\\
\bottomrule
\end{tabular*}\par}
\smallskip
{\footnotesize\raggedright The table averages metrics over 5 fits and 50 ensembles per fit, with 100 draws per ensemble. Coverage (Cov.), width, and Winkler refer to nominal 95\% intervals. Gaussian TiDE (dengue, H = 4) diverged in all five seeds at the learning rate tuned for EnTiDE (0.0165) and is excluded from all comparisons.
\par
}
\end{table}

\begin{table}[p]
\ContinuedFloat
\centering
\caption{Test performance for weekly epidemic forecasts in Venezuela (continued). Malaria results.}
{\fontsize{9}{10.7}\selectfont
\setlength{\tabcolsep}{3.4pt}
\begin{tabular*}{\linewidth}{@{\extracolsep{\fill}}l*{9}{r}@{}}
\toprule
Model & MAE & RMSE & CRPS & Cov. & Width & MASE & Winkler & Pinball$_{0.80}$ & Pinball$_{0.95}$\\
\midrule
\multicolumn{10}{@{}l}{\textbf{Malaria, 4 weeks}}\\
EnBlockRNN & 132 & 138 & 90 & 0.77 & 343 & 1.04 & 491 & 42.8 & 11.1\\
\textit{BlockRNN} & 125 & 131 & 79 & 1.00 & 620 & 0.98 & 620 & 26.8 & 10.2\\
EnTCN & 98 & 105 & 64 & 1.00 & 603 & 0.77 & 603 & 22.6 & 11.0\\
\textit{TCN} & 87 & 112 & 76 & 1.00 & 867 & 0.69 & 867 & 41.9 & 19.5\\
EnTransformer & 118 & 129 & 89 & 0.43 & 248 & 0.92 & 1,256 & 44.6 & 23.1\\
\textit{Transformer} & 241 & 271 & 180 & 0.75 & 703 & 1.89 & 2,690 & 106.9 & 68.5\\
EnTSMixer & 136 & 148 & 88 & 0.98 & 559 & 1.07 & 565 & 35.4 & 9.6\\
\textit{TSMixer} & 108 & 115 & 75 & 1.00 & 800 & 0.85 & 800 & 31.2 & 16.7\\
EnBEATS & 106 & 112 & 67 & 0.98 & 403 & 0.83 & 412 & 24.6 & 6.9\\
\textit{N-BEATS} & 109 & 129 & 80 & 0.95 & 749 & 0.86 & 885 & 28.9 & 14.9\\
EnHiTS & 69 & 79 & 49 & 0.96 & 382 & 0.54 & 418 & 28.1 & 11.1\\
\textit{N-HiTS} & 96 & 114 & 72 & 0.71 & 299 & 0.75 & 913 & 29.3 & 10.5\\
EnTiDE & 85 & 97 & 62 & 1.00 & 659 & 0.67 & 659 & 26.2 & 12.7\\
\textit{TiDE} & 136 & 156 & 99 & 0.97 & 938 & 1.07 & 965 & 40.0 & 19.1\\
\midrule
\multicolumn{10}{@{}l}{\textbf{Malaria, 13 weeks}}\\
EnBlockRNN & 201 & 233 & 177 & 0.34 & 528 & 1.58 & 4,382 & 120.3 & 107.6\\
\textit{BlockRNN} & 153 & 192 & 109 & 0.88 & 615 & 1.21 & 1,024 & 57.2 & 23.3\\
EnTCN & 152 & 186 & 107 & 0.92 & 697 & 1.20 & 930 & 58.9 & 21.6\\
\textit{TCN} & 243 & 286 & 170 & 0.91 & 1,142 & 1.91 & 1,419 & 95.7 & 37.3\\
EnTransformer & 185 & 215 & 153 & 0.42 & 293 & 1.45 & 3,521 & 53.9 & 21.6\\
\textit{Transformer} & 429 & 456 & 348 & 0.29 & 545 & 3.37 & 7,295 & 245.7 & 194.9\\
EnTSMixer & 112 & 142 & 83 & 0.82 & 417 & 0.88 & 819 & 44.3 & 19.8\\
\textit{TSMixer} & 123 & 154 & 90 & 0.98 & 768 & 0.97 & 805 & 42.0 & 18.0\\
EnBEATS & 153 & 187 & 146 & 0.17 & 56 & 1.20 & 5,193 & 50.9 & 34.8\\
\textit{N-BEATS} & 128 & 155 & 102 & 1.00 & 1,139 & 1.01 & 1,140 & 62.1 & 26.6\\
EnHiTS & 120 & 152 & 94 & 1.00 & 970 & 0.94 & 970 & 57.7 & 25.3\\
\textit{N-HiTS} & 118 & 147 & 139 & 1.00 & 2,043 & 0.93 & 2,043 & 106.3 & 55.7\\
EnTiDE & 263 & 302 & 229 & 0.28 & 267 & 2.07 & 6,191 & 76.8 & 35.3\\
\textit{TiDE} & 256 & 293 & 184 & 0.78 & 899 & 2.02 & 1,765 & 87.5 & 30.9\\
\bottomrule
\end{tabular*}\par}
\smallskip
{\footnotesize\raggedright The table averages metrics over 5 fits and 50 ensembles per fit, with 100 draws per ensemble. Coverage (Cov.), width, and Winkler refer to nominal 95\% intervals.\par}
\end{table}

\vspace{3pt}
\vspace{4pt}

For the longer forecasting horizon (H = 13), the relative performance of engression-based architectures becomes more dependent on the underlying epidemic dynamics and model architecture. On the dengue dataset, Gaussian TCN achieves the lowest CRPS, while EnTransformer, EnBEATS, and EnHiTS demonstrate improvements over their corresponding Gaussian benchmarks. In contrast, engression-based architectures remain competitive on the malaria dataset, with EnTSMixer achieving the lowest CRPS and MAE among all the considered models. These findings suggest that the advantages of engression in longer-term forecasting are sensitive to the temporal characteristics of the underlying process, particularly in the presence of substantial changes in epidemic dynamics.

The visual comparisons presented in Figure \ref{fig:eng-epidemic} further corroborate the quantitative findings. For the dengue dataset, several engression-based architectures more closely capture the increasing trend in observed case counts over the short-term forecasting horizon. The visual comparisons further illustrate the ability of engression-based architectures to capture evolving temporal patterns, particularly in short-term epidemic forecasting. Both modeling frameworks face similar challenges in anticipating emerging epidemic waves over longer forecasting horizons, highlighting the inherent complexity of forecasting rapidly changing epidemic dynamics.

Overall, engression shows favorable probabilistic forecasting performance, achieving a lower CRPS than Gaussian-likelihood training in 16 of the 27 architectural comparisons (59.3\%). In particular, EnTransformer and EnHiTS consistently outperform their Gaussian counterparts across all four dataset-horizon settings, while EnBEATS achieves improvements in three of the four settings. The engression-based models generally produce sharper prediction intervals, with widths typically ranging from 54\% to 70\% of those of their Gaussian counterparts, although their empirical coverage is comparatively lower. From a computational perspective, engression maintains comparable training efficiency, with aggregate training times of 790 s and 796 s for engression and Gaussian models, respectively, on the NVIDIA Tesla T4 GPU. These findings highlight the strength of engression for short-term probabilistic forecasting, where it improves on the Gaussian benchmark in 9 of 13 comparisons, while remaining competitive at the longer horizon, where it achieves the lowest CRPS for malaria and matches the Gaussian benchmark in half of the comparisons. The favorable performance of EnTransformer, EnHiTS and EnTSMixer further illustrates the flexibility of the engression framework in accommodating diverse temporal dynamics and forecasting requirements.


\subsection{Application to Spatiotemporal Forecasting}

\subsubsection{Data: Daily PM\texorpdfstring{$_{10}$}{10} concentrations in Mumbai}
For the multivariate experiment, we use daily average concentrations of particulate matter with diameter below 10 \textmu{}m (PM\textsubscript{10}, in \textmu{}g/m\textsuperscript{3}) recorded at 17 air-quality monitoring stations across Mumbai, India, from 1 January 2021 to 31 December 2024 (T = 1,461 days)\footnote{\url{https://github.com/ctanujit/GraphSVR}}, together with the latitude and longitude of each station. Each station is treated as a node, giving a multivariate series of dimension N = 17 with one feature per node.

\subsubsection{Experimental Setup}
The multivariate forecasting experiments follow the general experimental framework described in Section \ref{uni_exp_Setup}, with appropriate modifications to accommodate the spatiotemporal structure of the data. Selected aspects of the experimental configuration are adapted from \textcite{pathak2026}. We consider two forecasting horizons, corresponding to short-term (H = 30 days) and long-term (H = 90 days) forecasting, with respective validation windows of 60 and 120 days. For both horizons, a fixed lookback window of 60 days is employed, and the models jointly forecast PM\textsubscript{10} concentrations across all 17 monitoring stations from a single forecast origin. The observations are standardized independently for each monitoring station using the corresponding training statistics, and the forecasts are subsequently transformed back to their original scale for evaluation.

The three engression architectures, MVEN, GCEN and STEN, are trained by minimizing the energy score loss with $\beta$ = 1 and M = 2, using the Adam optimizer for 100 epochs with a batch size of 64. Following the hyperparameter optimization framework described in Section \ref{uni_exp_Setup}, each architecture is tuned separately for each forecasting horizon over 100 trials, with validation CRPS as the optimization objective. Validation forecasts are generated using 100 sample trajectories from non-overlapping forecast origins aligned with the end of the validation period. 

Spatial relationships among the monitoring stations are characterized using pairwise Haversine distances. For GCEN, a thresholded Gaussian-kernel adjacency matrix is constructed with $\tilde{\sigma}$\textsuperscript{2} = 0.995 and $\varepsilon$ = 0.077, resulting in a fully connected graph with self-loops under the adopted distance scaling. The graph convolutional module employs mean aggregation and concatenation-based feature combination. For STEN, spatial dependencies are represented through a row-normalized inverse-distance weight matrix. The distance decay parameter $\alpha$ and the maximum spatial lag L are selected from \{1, 2, 3\} during hyperparameter optimization, yielding $\alpha$ = 3 and L = 3 for the 30-day horizon, and $\alpha$ = 1 and L = 1 for the 90-day horizon. In contrast, MVEN operates as a purely multivariate temporal architecture without an explicit spatial module.

For comparative evaluation, we consider two probabilistic temporal models, DeepAR \parencite{salinas2020} and Prob-iTransformer \parencite{liu2024}, and three probabilistic spatiotemporal models, GpGp \parencite{guinness2018}, DiffSTG \parencite{wen2023} and STESN \parencite{huang2022}. The benchmark models retain their default or published hyperparameter configurations. DeepAR and Prob-iTransformer are implemented using the Darts \parencite{herzen2022} and GluonTS \parencite{alexandrov2020} libraries, respectively, while GpGp is implemented using its corresponding R package. For DiffSTG and STESN, we employ the authors' publicly available implementations. DiffSTG uses the same adjacency matrix as GCEN and retains its validation-based early stopping procedure, whereas the predictive uncertainty of STESN is assessed directly from its raw forecast ensembles, without additional calibration or spatial kriging.

To account for stochastic variability, experiments are conducted using five fixed random seeds \textcolor{blue}{(1--5)}. 
For each trained engression model, 50 independent forecast ensembles, each comprising 100 sample trajectories, are generated, whereas a single ensemble of 100 trajectories is generated per seed for each benchmark. Point forecasts and prediction intervals are constructed as described in Section \ref{uni_exp_Setup}. 
The engression architectures are implemented in the \texttt{stengression} Python package\footnote{\url{https://pypi.org/project/stengression/}}.

\subsubsection{Analysis of Results}

\begin{table}[tbp]
\centering
\caption{Test performance for daily PM$_{10}$ at 17 Mumbai monitoring stations. Each cell reports the mean across the five random seeds, with the standard deviation in parentheses.}
\label{tab:eng-mumbai}
{\fontsize{8.4}{10.2}\selectfont
\newcommand{\mumbaiscore}[2]{\raisebox{-0.38\height}{\shortstack[r]{#1\\[-0.5pt]{\fontsize{7.3}{8.2}\selectfont(#2)}}}}
\setlength{\tabcolsep}{2.45pt}
\begin{tabular*}{\linewidth}{@{\extracolsep{\fill}}l*{8}{r}@{}}
\toprule
Metric & DeepAR & \shortstack{Prob-\\iTransformer} & GpGp & DiffSTG & STESN & MVEN & GCEN & STEN\\
\midrule
\multicolumn{9}{@{}l}{\textbf{30 days}}\\
sMAPE & \mumbaiscore{20.35}{2.85} & \mumbaiscore{16.06}{0.27} & \mumbaiscore{23.87}{0.63} & \mumbaiscore{19.46}{1.33} & \mumbaiscore{27.82}{0.02} & \mumbaiscore{16.60}{0.77} & \mumbaiscore{22.37}{1.44} & \mumbaiscore{19.51}{3.02}\\[0.9pt]
MAE & \mumbaiscore{27.56}{2.96} & \mumbaiscore{22.33}{0.64} & \mumbaiscore{31.40}{0.78} & \mumbaiscore{25.84}{1.72} & \mumbaiscore{35.75}{0.03} & \mumbaiscore{23.31}{0.98} & \mumbaiscore{29.53}{1.79} & \mumbaiscore{26.30}{3.40}\\[0.9pt]
RMSE & \mumbaiscore{36.77}{3.93} & \mumbaiscore{30.29}{0.97} & \mumbaiscore{40.06}{0.85} & \mumbaiscore{33.44}{2.35} & \mumbaiscore{46.44}{0.03} & \mumbaiscore{31.26}{1.40} & \mumbaiscore{38.40}{2.74} & \mumbaiscore{33.97}{4.33}\\[0.9pt]
MASE & \mumbaiscore{1.38}{0.15} & \mumbaiscore{1.12}{0.03} & \mumbaiscore{1.57}{0.04} & \mumbaiscore{1.30}{0.09} & \mumbaiscore{1.79}{0.00} & \mumbaiscore{1.17}{0.05} & \mumbaiscore{1.48}{0.09} & \mumbaiscore{1.32}{0.17}\\[0.9pt]
RMSSE & \mumbaiscore{0.96}{0.10} & \mumbaiscore{0.79}{0.03} & \mumbaiscore{1.04}{0.02} & \mumbaiscore{0.87}{0.06} & \mumbaiscore{1.21}{0.00} & \mumbaiscore{0.81}{0.04} & \mumbaiscore{1.00}{0.07} & \mumbaiscore{0.89}{0.11}\\[0.9pt]
Pinball-80 & \mumbaiscore{9.36}{0.58} & \mumbaiscore{8.71}{0.76} & \mumbaiscore{11.36}{0.35} & \mumbaiscore{9.67}{1.75} & \mumbaiscore{24.25}{0.03} & \mumbaiscore{11.11}{0.68} & \mumbaiscore{14.68}{2.06} & \mumbaiscore{12.11}{1.78}\\[0.9pt]
Pinball-95 & \mumbaiscore{4.11}{0.59} & \mumbaiscore{3.79}{0.43} & \mumbaiscore{4.77}{0.18} & \mumbaiscore{4.61}{0.99} & \mumbaiscore{27.02}{0.04} & \mumbaiscore{7.03}{0.45} & \mumbaiscore{9.83}{1.90} & \mumbaiscore{7.68}{1.44}\\[0.9pt]
$\rho_{0.5}$ risk & \mumbaiscore{0.20}{0.02} & \mumbaiscore{0.16}{0.01} & \mumbaiscore{0.23}{0.01} & \mumbaiscore{0.19}{0.01} & \mumbaiscore{0.26}{0.00} & \mumbaiscore{0.17}{0.01} & \mumbaiscore{0.21}{0.01} & \mumbaiscore{0.19}{0.02}\\[0.9pt]
$\rho_{0.9}$ risk & \mumbaiscore{0.09}{0.01} & \mumbaiscore{0.09}{0.01} & \mumbaiscore{0.11}{0.00} & \mumbaiscore{0.10}{0.02} & \mumbaiscore{0.38}{0.00} & \mumbaiscore{0.13}{0.01} & \mumbaiscore{0.18}{0.03} & \mumbaiscore{0.14}{0.02}\\[0.9pt]
CRPS & \mumbaiscore{20.20}{1.28} & \mumbaiscore{16.87}{0.70} & \mumbaiscore{23.75}{0.35} & \mumbaiscore{18.99}{1.28} & \mumbaiscore{35.17}{0.03} & \mumbaiscore{18.11}{0.69} & \mumbaiscore{23.07}{1.75} & \mumbaiscore{20.01}{2.60}\\[0.9pt]
Winkler score & \mumbaiscore{196.51}{13.04} & \mumbaiscore{185.71}{16.51} & \mumbaiscore{238.21}{3.31} & \mumbaiscore{197.69}{26.07} & \mumbaiscore{1357.36}{3.05} & \mumbaiscore{294.68}{15.34} & \mumbaiscore{391.63}{56.44} & \mumbaiscore{314.46}{52.31}\\[0.9pt]
Coverage (95\%) & \mumbaiscore{0.99}{0.01} & \mumbaiscore{0.97}{0.01} & \mumbaiscore{1.00}{0.00} & \mumbaiscore{0.99}{0.01} & \mumbaiscore{0.04}{0.00} & \mumbaiscore{0.72}{0.02} & \mumbaiscore{0.66}{0.03} & \mumbaiscore{0.72}{0.05}\\[0.9pt]
Width (95\%) & \mumbaiscore{193.02}{15.81} & \mumbaiscore{167.64}{19.90} & \mumbaiscore{237.07}{3.15} & \mumbaiscore{192.69}{29.79} & \mumbaiscore{4.04}{0.17} & \mumbaiscore{67.42}{2.78} & \mumbaiscore{68.16}{6.33} & \mumbaiscore{74.06}{5.36}\\[0.9pt]
\midrule
\multicolumn{9}{@{}l}{\textbf{90 days}}\\
sMAPE & \mumbaiscore{52.89}{9.99} & \mumbaiscore{28.65}{1.09} & \mumbaiscore{35.70}{0.58} & \mumbaiscore{71.47}{16.41} & \mumbaiscore{38.44}{0.03} & \mumbaiscore{37.51}{10.05} & \mumbaiscore{29.54}{0.94} & \mumbaiscore{29.58}{1.54}\\[0.9pt]
MAE & \mumbaiscore{53.09}{6.73} & \mumbaiscore{31.91}{1.39} & \mumbaiscore{37.85}{0.65} & \mumbaiscore{65.00}{9.09} & \mumbaiscore{40.58}{0.03} & \mumbaiscore{38.82}{9.47} & \mumbaiscore{32.60}{1.35} & \mumbaiscore{32.24}{1.37}\\[0.9pt]
RMSE & \mumbaiscore{65.66}{6.37} & \mumbaiscore{41.94}{1.13} & \mumbaiscore{46.64}{0.75} & \mumbaiscore{76.97}{8.62} & \mumbaiscore{49.08}{0.03} & \mumbaiscore{49.34}{10.09} & \mumbaiscore{42.67}{1.70} & \mumbaiscore{42.52}{1.41}\\[0.9pt]
MASE & \mumbaiscore{2.63}{0.33} & \mumbaiscore{1.58}{0.07} & \mumbaiscore{1.87}{0.03} & \mumbaiscore{3.22}{0.45} & \mumbaiscore{2.01}{0.00} & \mumbaiscore{1.92}{0.47} & \mumbaiscore{1.61}{0.07} & \mumbaiscore{1.60}{0.07}\\[0.9pt]
RMSSE & \mumbaiscore{1.69}{0.16} & \mumbaiscore{1.08}{0.03} & \mumbaiscore{1.20}{0.02} & \mumbaiscore{1.98}{0.22} & \mumbaiscore{1.26}{0.00} & \mumbaiscore{1.27}{0.26} & \mumbaiscore{1.10}{0.04} & \mumbaiscore{1.09}{0.04}\\[0.9pt]
Pinball-80 & \mumbaiscore{16.40}{1.46} & \mumbaiscore{12.49}{0.12} & \mumbaiscore{13.19}{0.17} & \mumbaiscore{31.13}{6.48} & \mumbaiscore{23.98}{0.01} & \mumbaiscore{20.84}{8.64} & \mumbaiscore{11.48}{0.42} & \mumbaiscore{16.09}{2.20}\\[0.9pt]
Pinball-95 & \mumbaiscore{6.69}{0.89} & \mumbaiscore{5.34}{0.25} & \mumbaiscore{5.48}{0.11} & \mumbaiscore{15.10}{6.27} & \mumbaiscore{25.51}{0.08} & \mumbaiscore{17.58}{11.56} & \mumbaiscore{5.42}{0.53} & \mumbaiscore{12.81}{3.08}\\[0.9pt]
$\rho_{0.5}$ risk & \mumbaiscore{0.45}{0.06} & \mumbaiscore{{0.28}}{0.01} & \mumbaiscore{0.32}{0.01} & \mumbaiscore{0.56}{0.08} & \mumbaiscore{0.35}{0.00} & \mumbaiscore{0.33}{0.08} & \mumbaiscore{0.28}{0.01} & \mumbaiscore{0.28}{0.01}\\[0.9pt]
$\rho_{0.9}$ risk & \mumbaiscore{0.18}{0.02} & \mumbaiscore{0.14}{0.00} & \mumbaiscore{0.15}{0.00} & \mumbaiscore{0.39}{0.11} & \mumbaiscore{0.43}{0.00} & \mumbaiscore{0.33}{0.18} & \mumbaiscore{0.14}{0.01} & \mumbaiscore{0.25}{0.05}\\[0.9pt]
CRPS & \mumbaiscore{35.73}{2.66} & \mumbaiscore{23.21}{0.60} & \mumbaiscore{27.44}{0.35} & \mumbaiscore{47.37}{6.63} & \mumbaiscore{40.15}{0.02} & \mumbaiscore{32.82}{10.89} & \mumbaiscore{24.52}{1.00} & \mumbaiscore{26.22}{1.91}\\[0.9pt]
Winkler score & \mumbaiscore{321.44}{60.14} & \mumbaiscore{232.58}{5.84} & \mumbaiscore{262.31}{3.85} & \mumbaiscore{512.79}{201.20} & \mumbaiscore{1565.96}{5.72} & \mumbaiscore{798.99}{585.18} & \mumbaiscore{327.01}{75.73} & \mumbaiscore{576.52}{122.15}\\[0.9pt]
Coverage (95\%) & \mumbaiscore{0.92}{0.04} & \mumbaiscore{0.91}{0.01} & \mumbaiscore{0.99}{0.00} & \mumbaiscore{0.68}{0.21} & \mumbaiscore{0.02}{0.00} & \mumbaiscore{0.49}{0.27} & \mumbaiscore{0.73}{0.07} & \mumbaiscore{0.51}{0.08}\\[0.9pt]
Width (95\%) & \mumbaiscore{232.01}{15.68} & \mumbaiscore{158.78}{4.21} & \mumbaiscore{252.25}{2.56} & \mumbaiscore{139.49}{46.80} & \mumbaiscore{3.09}{0.23} & \mumbaiscore{69.36}{33.01} & \mumbaiscore{90.96}{15.64} & \mumbaiscore{61.57}{8.83}\\[0.9pt]
\bottomrule
\end{tabular*}\par}
\smallskip
\end{table}

\begin{figure}[tbp]
\centering
\includegraphics[width=\linewidth,keepaspectratio]{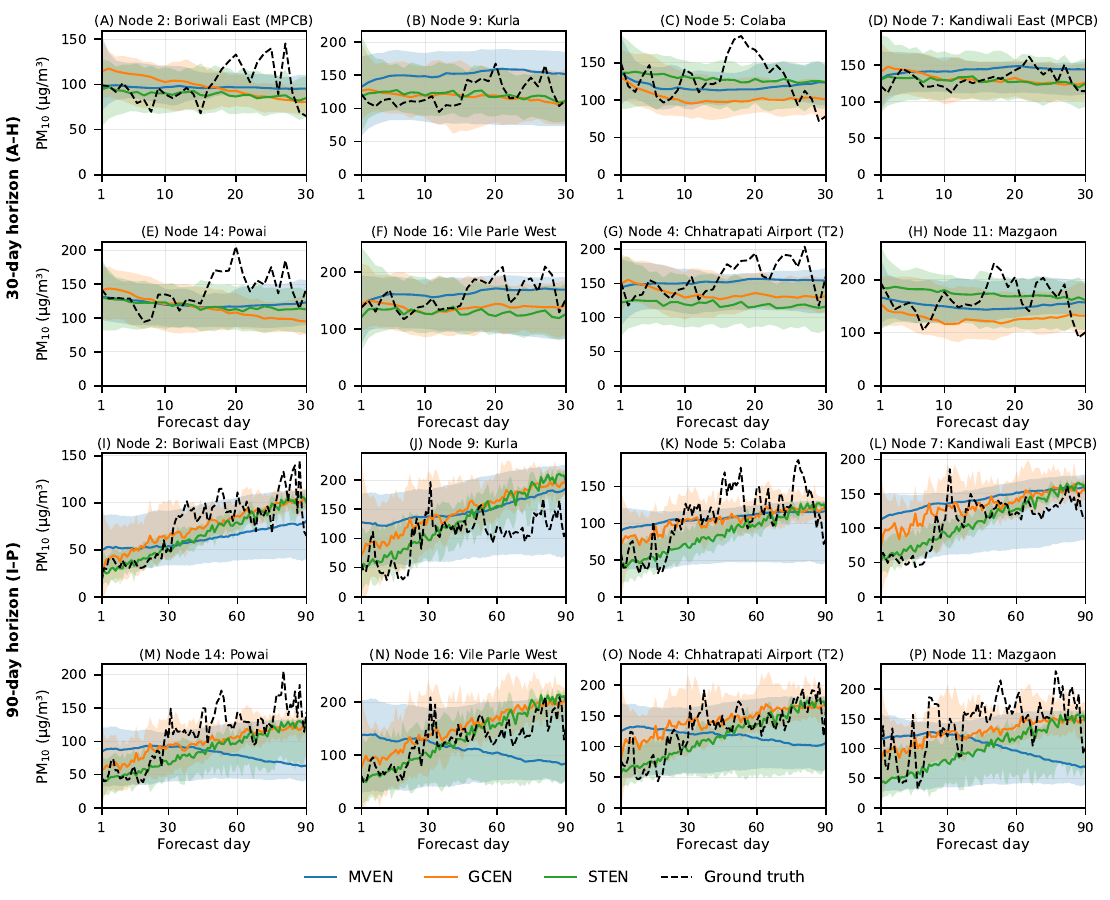}
\caption{Out-of-sample forecasts of the three engression-based architectures (MVEN, GCEN and STEN) at eight selected air-quality monitoring stations in Mumbai for the 30-day (A--H) and 90-day (I--P) forecasting horizons. Solid lines show the median forecasts and dashed lines the observed test values; shaded bands show the 95\% prediction intervals. For each model and horizon, the run with the median test CRPS across the five seeds is displayed, and forecast draws are truncated at zero.}
\label{fig:eng-mumbai}
\end{figure}

Table \ref{tab:eng-mumbai} presents the comparative forecasting performance of the engression-based models and their probabilistic benchmarks on the Mumbai PM\textsubscript{10} dataset, while Figure \ref{fig:eng-mumbai} illustrates the out-of-sample forecasts and corresponding 95\% prediction intervals. The empirical results highlight the applicability of engression to multivariate and spatiotemporal forecasting and provide insights into the contribution of different spatial modeling strategies across forecasting horizons.

For the short-term forecasting horizon (H = 30), MVEN demonstrates competitive performance in terms of both point and probabilistic forecasting accuracy, achieving the second-lowest values across all five point forecasting metrics, as well as CRPS metric, closely following Prob-iTransformer. 
These findings illustrate the capability of the engression framework to generate competitive multivariate probabilistic forecasts without explicitly incorporating spatial dependencies. The favourable performance of MVEN relative to the spatial engression architectures further suggests that multivariate temporal modeling provides an effective representation of the underlying dynamics at the shorter forecasting horizon in the considered application.

\vspace{10pt}
At the longer forecasting horizon (H = 90), the benefits of incorporating explicit spatial dependencies within the engression framework become more pronounced. Both GCEN and STEN demonstrate improvements over MVEN across several point and probabilistic forecasting metrics, reducing CRPS by approximately 25.3\% and 20.1\%, respectively. Furthermore, GCEN and STEN outperform all the considered spatiotemporal benchmarks in terms of CRPS, while maintaining point forecasting accuracy comparable to Prob-iTransformer. In particular, STEN achieves an MAE of 32.24, compared with 31.91 for Prob-iTransformer. These findings highlight the flexibility of engression in accommodating spatial modeling mechanisms and suggest that the incorporation of spatial information can contribute to improved predictive performance over extended forecasting horizons.

GCEN achieves the lowest pinball loss at the 0.80 quantile and the second-lowest pinball loss at the 0.95 quantile at the longer forecasting horizon. These results provide further evidence of the potential of spatial engression architectures for multivariate probabilistic forecasting and the estimation of upper predictive quantiles, which are of particular relevance in environmental monitoring applications. Overall, the empirical findings demonstrate the versatility of engression as a framework for probabilistic multivariate and spatiotemporal forecasting. The competitive performance of MVEN at the shorter forecasting horizon and the improvements achieved by GCEN and STEN at the longer horizon highlight the potential of adapting the engression framework to different forecasting requirements through appropriate temporal and spatial modeling mechanisms. 

\subsection{Limitations of the Study}

A limitation of the univariate forecasting experiments concerns the sensitivity of model performance to the epidemic regimes represented in the validation and test periods. This is particularly evident in the dengue dataset, where, for the longer forecasting horizon \textit{H = 13}, the validation period predominantly corresponds to the declining phase of the preceding epidemic wave, whereas the test period coincides with the emergence of a new wave. Specifically, weekly case counts decrease from approximately 2,000 to 450--670 during validation but increase from 688 to 2,126 during testing. This discrepancy may limit the effectiveness of hyperparameter selection based on validation performance and partly explain the systematic underestimation and inadequate prediction interval coverage observed at the longer horizon. Although the validation period for the shorter horizon captures the initial upward trend, accurately anticipating the evolving epidemic dynamics remains challenging. Furthermore, the evaluation of each forecasting horizon over a single test window limits the generalizability of the empirical findings across different stages of the epidemic cycle. A more extensive rolling-origin evaluation spanning multiple epidemic waves would enable a more robust assessment of predictive performance and uncertainty quantification under varying epidemiological conditions. The Gaussian benchmarks reuse the hyperparameters optimized for their corresponding engression architectures rather than undergoing independent hyperparameter optimization. Although this facilitates a controlled comparison, configurations selected under energy-score training may not be equally suitable for Gaussian likelihood-based training. Independent hyperparameter optimization under comparable computational budgets would enable a fairer assessment of their relative forecasting performance. 

In the spatiotemporal experiment, the primary limitation concerns the calibration of engression-based predictive distributions. Despite their competitive predictive accuracy on the Mumbai PM\textsubscript{10} dataset, the engression models produce relatively narrow prediction intervals with empirical coverage below the nominal 95\% level, indicating an underestimation of predictive uncertainty. Further investigation into calibration techniques may improve the reliability of these probabilistic forecasts. Another limitation arises from the reliance on historical observations in both univariate and spatiotemporal forecasting experiments, without explicitly incorporating relevant exogenous variables. While epidemic transmission may be influenced by meteorological conditions, environmental variability and public health interventions, PM\textsubscript{10} concentrations are affected by meteorological conditions, emission patterns and human activities. Incorporating such information into the engression-based forecasting framework represents a promising direction for improving predictive accuracy and uncertainty quantification.

\section{Conclusion}
\label{sec:conclusion}

Engression is a deep distributional regression approach that estimates a conditional distribution. For time series, the choice of response block determines whether the fitted objective evaluates individual forecast leads or complete trajectories. Spatial encoders extend the conditioning information across sites. Joint variation in generated forecasts also depends on the decoder and the latent variables it uses.

In the epidemic studies, the relative performance of engression and the Gaussian likelihood varied with the series, architecture, and forecast horizon. In Mumbai, GCEN and STEN achieved lower CRPS than MVEN in the 90-day test window. In the spatial study, the longer window starts at an earlier date, and performance differences between windows therefore reflect their different conditions as well as forecast length.

Calibration and representation of dependence remain separate empirical questions for future research. Other future research can address the problems of forecasting extreme time series and zero-inflated time series using engression. 

\printbibliography[title={References}]
\end{document}